\documentclass[lettersize,journal]{IEEEtran}
\usepackage{amsmath,amsfonts}
\usepackage{algorithmic}
\usepackage{algorithm}
\usepackage{array}
\usepackage[caption=false,font=normalsize,labelfont=sf,textfont=sf]{subfig}
\usepackage{textcomp}
\usepackage{stfloats}
\usepackage{url}
\usepackage{verbatim}
\usepackage{graphicx}
\usepackage{cite}
\usepackage{tabularx}
\usepackage{booktabs}
\usepackage{amsmath}
\usepackage{booktabs}
\usepackage{xcolor}

\IEEEpubid{%
	\parbox[t]{\textwidth}{%
		\scriptsize
		Copyright \copyright\ 2026 IEEE. Personal use of this material is permitted.
		However, permission to use this material for any other purposes must be obtained
		from the IEEE by sending an email to pubs-permissions@ieee.org.
}}

\begin{document}

\title{DemoChain: Decoupled Motion-Chain for Multi-Action Video Generation}

\author{Xuehan Hou, Hongyu Zhang, Ailing Zhang, Ruochong Zheng, Yufan Deng, 

Yuxin Qin, Mulan Yang, Chang Liu and Jie Chen.
\vspace{-25pt}
\thanks{This work was supported in part by the New Generation Artificial Intelligence-National Science and Technology Major Project (No. 2025ZD0122702), the Shenzhen Medical Research Funds in China (No. B2302037), Natural Science Foundation of China (No. 62406167, U24B6012, 61972217, 32071459, 62176249, 62006133, 62271465), and AI for Science (AI4S)-Preferred Program, Peking University Shenzhen Graduate School, China, and  the Shenzhen Loop Area Institute under grant FPF10120250014.
 \emph{(X. Hou and H. Zhang contributed equally to this work.)} \emph{(Corresponding author: Jie Chen, Chang Liu)}}

\thanks{X. Hou, A. Zhang, and Y. Qin are with the School of Electronic and Computer Engineering, Peking University, Shenzhen
 518055, China (e-mail: 2401212849@stu.pku.edu.cn; 2401212889@stu.pku.edu.cn; 2401212803@stu.pku.edu.cn).}
 \thanks{H. Zhang, R. Zheng, and Y. Deng are with the School of Electronic and Computer Engineering, Peking University, Shenzhen
 518055, China and also with School of Al for Science, Peking University, Shenzhen 518055, China (e-mail: zhanghy@stu.pku.edu.cn;  rczheng@stu.pku.edu.cn; dengyufan10@stu.pku.edu.cn;).}
\thanks{M. Yang is with the School of Management, Fudan University, Shanghai 200433, China (e-mail: 25210690066@m.fudan.edu.cn).}
\thanks{C. Liu is with the Department of Automation, Tsinghua University,
 Beijing 100084, China (e-mail: liuchang2022@tsinghua.edu.cn).}
\thanks{J. Chen is with the School of Intelligence Science and Engineering, Harbin Institute of Technology, Shenzhen 518055, China, the Pengcheng Laboratory, Shenzhen 518055, China, the School of Electronic and Computer Engineering, Peking University, Shenzhen 518055, China, and also with the School of Al for Science, Peking University, Shenzhen 518055, China (e-mail: jiechen2019@pku.edu.cn).}
}
\markboth{Journal of \LaTeX\ Class Files,~Vol.~14, No.~8, August~2021}%
{Shell \MakeLowercase{\textit{et al.}}: A Sample Article Using IEEEtran.cls for IEEE Journals}

\maketitle

\begin{abstract}

Multi-action human video generation, an emerging subfield within human animation, aims to produce a video where a character performs a coherent sequence of multiple actions based on user-provided reference images and textual prompts. Existing Image-to-Video (I2V) models, often relying on monolithic architectures, frequently fail to produce complete and logically ordered motions due to their inherent struggle with complex temporal reasoning. In this work, we present \textbf{DemoChain}, a novel decoupled paradigm that reframes this problem by separating high-level action planning from low-level visual rendering. Our core idea is to distill physical motion priors from Multimodal Large Language Models (MLLMs) in a “Motion-Chain” manner to guide the generation process. First, in the action planning stage, we introduce the \textbf{Key Motion Reasoning} module, which leverages the physical motion priors embedded in the MLLM to generate fine-grained and descriptive prompts. This process translates a concise user prompt into a sequence of fine-grained textual descriptions that capture the latent kinematic principles of each action. Subsequently, to better leverage the distilled physical priors, we propose a \textbf{Motion Prior Visualization} module. By visualizing the descriptions with an image proxy and then purifying them into background-invariant skeleton sequences, this module translates abstract textual priors into explicit geometric constraints. These skeletons are then served as direct spatiotemporal guidance for a pre-trained I2V model, steering the generation process to ensure precise motion execution while maintaining character consistency. Extensive experiments on our newly constructed Multi-Action Human Animation (MAHA) benchmark demonstrate that DemoChain significantly outperforms existing I2V models and other specialized methods in both action integrity and motion fidelity, proving the superiority and effectiveness of our paradigm. Code will be publicly available on GitHub.

\end{abstract}

\section{Introduction}
\label{sec:intro}

\begin{figure*}[h]
\centering
  \includegraphics[width=1.0\linewidth]{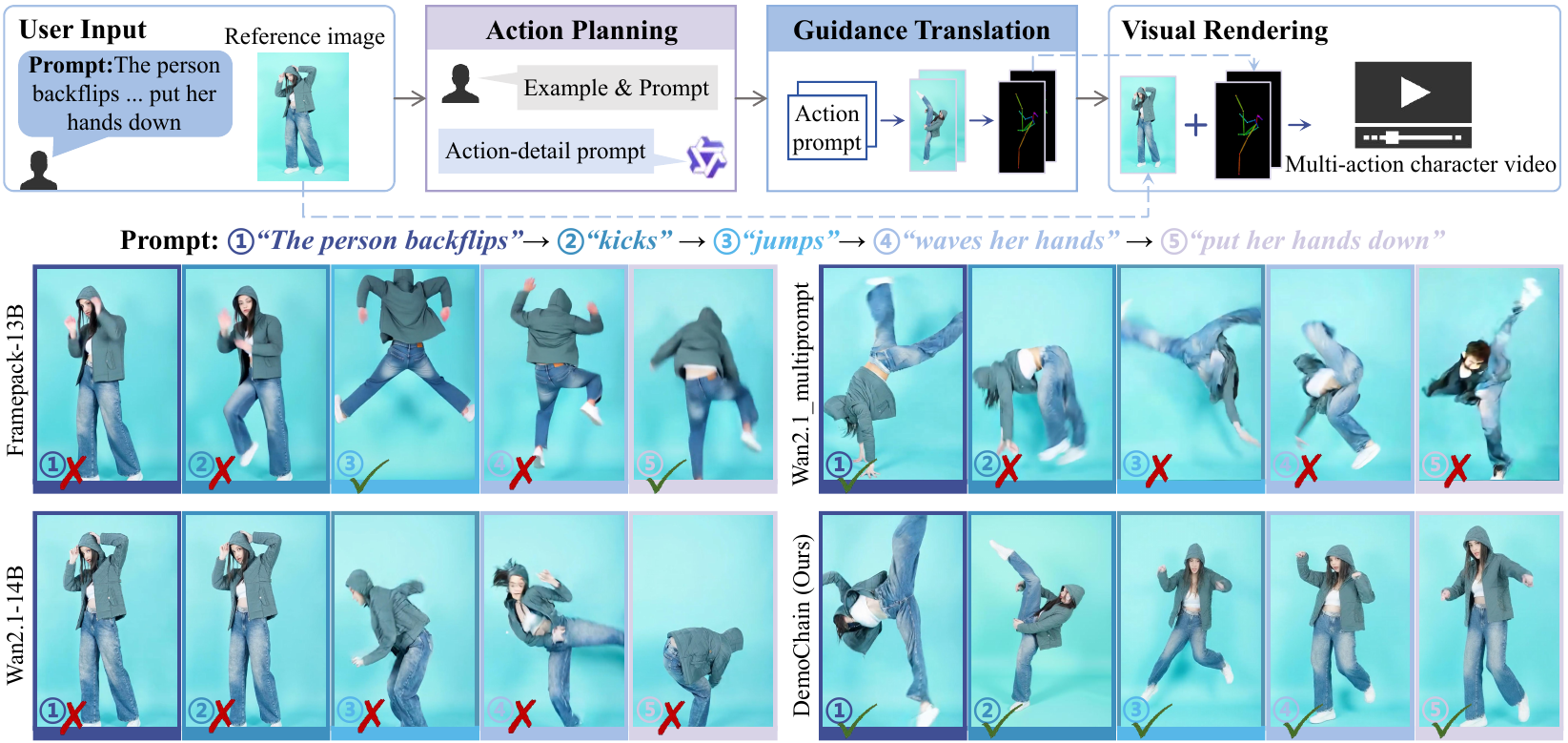}
\caption{Training-free multi-action human video generation. DemoChain decouples high-level planning from low-level rendering. (1) Action Planning: It first distills motion priors from an MLLM to generate a fine-grained semantic plan for the action sequence. (2) Guidance Translation: This abstract plan is then translated into explicit spatiotemporal guidance by visualizing it via an image proxy and purifying the result into a clean skeleton sequence. (3) Visual Rendering: This sequence guides a pre-trained I2V model to generate the final video. The visual comparison demonstrates that monolithic I2V models struggle with the complex prompt, leading to action omissions and disorder. In contrast, our decoupled approach, DemoChain, achieve superior fidelity and temporal coherence, correctly executing all specified actions.}

\label{fig1:introduction}
\end{figure*}

\IEEEPARstart{W}{ith} the rise of video diffusion models~\cite{hacohen2024ltx, wang2025lavie, wang2025wan}, human video generation has made significant progress. However, despite the success of generating short clips containing single actions~\cite{ma2024follow,guo2024i2v-adapter}, a more ambitious and practical frontier—multi-action human video generation—remains a significant challenge. This task requires synthesizing a coherent sequence of distinct actions performed by a character, often from a single prompt~\cite{storyeval}. In this work, we focus on sequential single-person multi-action generation: given a single reference image of one person and a prompt specifying a temporally ordered sequence of distinct actions, we aim to synthesize a video in which that character performs the actions in order while preserving identity and background. Settings involving multi-person interaction or complex multi-character motion composition are beyond the scope of this work and left as future directions.

\IEEEpubidadjcol


Existing mainstream video generation frameworks, often built upon pre-trained Image-to-Video (I2V) backbones~\cite{DynamiCrafter, kong2024hunyuanvideo, wang2025wan}, exhibit critical deficiencies when tasked with complex action sequences. These models rely only on holistic text guidance, struggling to deeply comprehend and parse the complex temporal dynamics and causal relationships embedded within multi-action prompts. This lack of high-level semantic understanding causes the model to lose its way during low-level pixel-generation, resulting in synthesized videos that frequently suffer from action omissions, illogical motion transitions, and even character distortions~\cite{10848181, 11134493, 10915618}.

We argue that these failures are not incidental but are symptomatic of a fundamental limitation in their monolithic, end-to-end design. Such architectures improperly entangle high-level conceptual tasks (such as temporal reasoning and action planning) with low-level pixel-generation tasks (such as texture and motion rendering) within a single network. This forces a single model to simultaneously act as both a planner and a renderer, a task for which it is ill-equipped, especially given the scarcity of multi-action training data.

To address this issue, we propose a paradigm shift from monolithic architectures to a decoupled, plan-and-render framework. The core principle of our approach is to decompose the complex task of multi-action generation into two more manageable subproblems: (1) a high-level planning stage where action sequences are derived through semantic understanding and reasoning. Inspired by the Chain-of-Thought (CoT) reasoning in LLMs~\cite{shao2024visual,li2025perception}, we decompose the complex generation task into a “Motion-Chain” by distilling the physical motion priors from an MLLM. (2) a low-level rendering stage, which faithfully follows action sequences to generate video output. 

This decoupled paradigm allows us to leverage the unique strengths of different specialized models: namely, the physical prior knowledge and reasoning capabilities of MLLMs for planning and the generative capabilities of I2V models for rendering.

Thus, this paper introduces DemoChain, a novel framework that serves as a concrete realization of this decoupled paradigm. As illustrated in Fig. \ref{fig1:introduction}, DemoChain operationalizes the plan-and-render strategy through two core modules. First, in the action planning stage, our Key Motion Reasoning (KMR) module leverages an MLLM~\cite{gpt4o} to distill its latent motion priors. Translates a concise user prompt into a structured, fine-grained sequence of textual descriptions, effectively forming the Motion-Chain in textual space. Second, in the guidance translation stage, the Motion Prior Visualization (MPV) module converts this abstract motion prior into explicit spatiotemporal guidance which translates the Motion-Chain from textual space to visual space. It employs an image proxy~\cite{Kontext} to visualize the action descriptions, followed by a purification-like process that extracts clean, background-invariant human skeletons. This transforms the semantic plan into precise geometric constraints, a robust form of guidance widely explored for controllable generation~\cite{9631236}. Finally, in the visual rendering stage, a pre-trained I2V model~\cite{wang2025unianimate} conditioned on a pose-guided LoRA uses the skeleton sequence to render the final video, ensuring high motion fidelity while preserving character and background consistency.
Given the absence of a dedicated benchmark for this task, we developed the Multi-Action Human Animation (MAHA) benchmark to facilitate evaluation. Extensive experiments on MAHA demonstrate that DemoChain effectively guides characters to perform fine-grained actions while simultaneously maintaining temporal and spatial consistency. Our approach significantly outperforms existing methods in both qualitative and quantitative evaluations. 

Beyond a specific technique, DemoChain offers a new pathway: treating multimodal models as reasoning modules that complement, rather than replace, generative models in constructing knowledge-intensive and complex visual narratives. This approach decouples high-level planning from low-level rendering, enabling more modular and controllable video generation.

In summary, our contributions are:
\begin{itemize}
\item We propose a novel decoupled paradigm for multi-action video generation that separates high-level action planning from low-level visual rendering, offering a more robust and interpretable solution to complex sequence generation.
\item We present DemoChain, a training-free instantiation of this paradigm, which introduces a “Motion-Chain" method to effectively translate abstract motion knowledge from MLLMs into explicit skeleton guidance for precise generative control.
\item We construct the MAHA, a new benchmark for evaluating multi-action human video generation. In this benchmark, DemoChain demonstrates substantial improvements in action accuracy and temporal fluency over existing approaches. Our method operates entirely at inference time, requires no external training data, and adds minimal computational overhead.
\end{itemize}
\section{Related Work}

\subsection{Image-to-video generation.} 
With the development of text-to-video (T2V) foundation models~\cite{blattmann2023VideoLDM,chen2024videocrafter2}, image-to-video (I2V) generation has also made notable progress by incorporating reference images as an additional conditioning input~\cite{ImagenVideo, SVD, magref}. Early I2V works augmented U-Net-based image generators~\cite{ronneberger2015unet, SDXL} with temporal modules to infuse motion~\cite{guo2023animatediff, DynamiCrafter, guo2024i2v-adapter, text2video-zero}. The recent advent of Diffusion Transformers (DiTs) has further propelled the field, with models like CogVideoX~\cite{yang2024cogvideox}, HunyuanVideo~\cite{kong2024hunyuanvideo}, and Wan2.1~\cite{wang2025wan} leveraging full spatiotemporal attention to generate videos of unprecedented fidelity~\cite{opensora-plan}. Several works in this field have focused on improving temporal consistency and visual quality within this framework~\cite{10915618, 11145152, 9161024,10909303,hou2026anchor}. To further enhance generation quality, recent studies have explored introducing external priors. For instance, GSDiff~\cite{10916838} leverages the synergy between instruction-tuned LLMs and diffusion models for video reconstruction, while RF-Rotation~\cite{10801253} introduces a novel pose representation to explicitly ensure physical motion stability. Beyond text-only conditioning, EnergyViD~\cite{energyvid2025} proposes a training-free energy-guided diffusion framework that steers a pre-trained video model with diverse external conditions such as pose sequences in a zero-shot manner. However, such energy-guided controllable generation still assumes that a valid conditioning signal (e.g., a target pose sequence) is already available, whereas our work focuses on autonomously deriving a logically ordered multi-action skeleton sequence purely from a textual prompt.

However, despite their success in reconstructing existing videos or generating simple motions, these models operate under a monolithic paradigm. They inherently entangle high-level semantic reasoning with low-level pixel generation in a single, end-to-end network. This design proves brittle for complex, compositional tasks such as multi-action generation, where models frequently fail to maintain logical consistency, resulting in disordered and omitted actions~\cite{wu2025mindthetime, zhang2025magiccomp}. This limitation highlights a fundamental architectural bottleneck that cannot be solved simply by scaling up the data or the size of the model. Unlike the aforementioned works that focus on stabilization or reconstruction, DemoChain directly addresses this bottleneck in open-domain generation by translating text-based kinematic priors into sequential 2D guidance, thereby completely decoupling logical reasoning from pixel rendering without retraining.

\begin{figure*}[!ht]
\centering
  \includegraphics[width=1.0\linewidth]{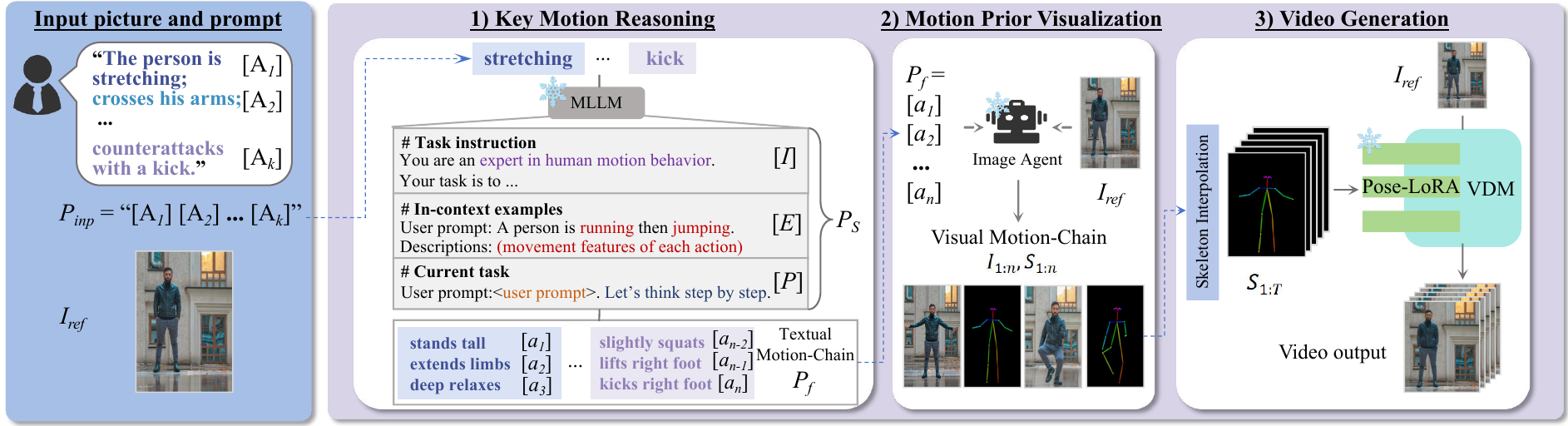}
\caption{Overview of DemoChain. To better leverage the motion priors embedded in MLLMs for guiding multi-action video generation, we propose a three-step pipeline.
Step 1: In Key Motion Reasoning module, we distill action priors to generate textual Motion-Chain of the key actions.
Step 2: In Motion Prior Visualization module, we use image proxies together with the reference image to translate the Motion-Chain from textual space to visual space, then purify them by extracting skeletons free of character details and backgrounds.
Step 3: Finally, we complete the skeleton sequence to guide the generation of multi-action human videos.
  }
\label{fig2:method}
\end{figure*}

\subsection{Multi-Action Human Video Generation.} 
To address the weakness of monolithic models in multi-action generation, one common strategy is iterative inference, which sequentially generates sub-actions conditioned on previous outputs~\cite{cai2025ditctrl, kim2025tuningfree-me, oh2024mevg}. However, this procedural workaround suffers from significant inference overhead and cumulative errors, where early artifacts propagate and degrade long-video generation~\cite{framepack, 10789221}.

Another approach leverages explicit 2D pose sequences for precise motion control, popular in avatar animation~\cite{follow-your-pose, wang2025unianimate, 9370116}. Along this line, SCFM~\cite{scfm2024} introduces a self-calibration flow to establish precise spatial correspondence between a reference image and a target pose for pose-guided human synthesis, PMG~\cite{pmg2025} progressively generates controllable human motion from text and a few given frames, and expressive human volumetric video generation~\cite{expressive2025} enforces rich-text constraints via a gradient-guided adaptation mechanism. Yet these methods still depend on a pre-existing target pose, reference frames, or task-specific optimization, whereas DemoChain autonomously derives the entire multi-action skeleton sequence from a pure textual prompt in a fully training-free manner.
Yet, relying on pre-existing reference videos makes these methods inflexible for open-domain, prompt-driven generation, restricting them mainly to motion reenactment.

More broadly, a line of work targets controllable complex human motion and pose-guided animation. Text-to-Skeleton Cascades~\cite{taghipour2026} generates skeleton guidance directly from text for complex motion video, whereas we instead visualize an MLLM-distilled Motion-Chain via an image proxy to obtain perspective-consistent skeletons, avoiding the geometric distortion of direct text-to-skeleton generation. Hypermotion~\cite{xu2025hypermotion} is a DiT-based pose-guided renderer for complex motions; it is complementary to our framework, as it addresses high-fidelity rendering given a pose sequence, which our upstream planning stage autonomously produces from text. Unlike these methods, which either generate skeletons directly from text or assume a pre-existing pose/driving signal, DemoChain decouples high-level multi-action planning from low-level rendering in a fully training-free manner. We emphasize that our target setting is sequential single-person multi-action generation; interaction scenarios and multi-character motion composition are beyond the scope of this work.

Open-domain multi-action generation inherently requires deep semantic understanding of action sequences. MLLMs~\cite{glm2024chatglm, yang2025qwen3, gpt4o} offer strong reasoning capabilities, and recent works like VLLM-LAD~\cite{11447288}, OC-2-Reasoning~\cite{10638077}, and MCCE-REC~\cite{10681116} have successfully exploited them for anomaly detection, event prediction, and zero-shot comprehension. However, these applications are predominantly diagnostic or predictive. Applying MLLMs to generative planning faces a severe modality gap: while excelling at high-level semantics, they struggle to output spatially precise geometric data like skeleton coordinates without distortion.

In contrast to these diagnostic and monolithic paradigms, DemoChain strictly decouples the problem. It utilizes MLLMs as proactive kinematic planners to prevent the ``semantic collapse'' often seen in end-to-end networks. By combining an MLLM for high-level semantic planning with a pose-conditioned I2V model as a low-level renderer, our method bridges the modality gap. Specifically, it translates abstract logical reasoning into concrete, executable motion chains via a robust skeleton representation, enabling a source-pose-free, single-inference paradigm.


\section{Method}
\subsection{Design Overview}
In this section, we introduce the overall design concept of DemoChain. The architecture of DemoChain is rooted in our decoupled, plan-and-render paradigm. It integrates and distills the motion understanding knowledge of MLLMs to generate  a “Motion-Chain" and then visualizes it through a proxy model as explicit guidance to drive the generation of multi-action human videos. 
Explicit geometric guidance, such as human skeleton sequences, is essential for achieving precise and complex motion control. A tempting yet flawed direction would be to leverage an MLLM's reasoning capabilities to directly generate a complete skeleton sequence from a user's prompt. However, our preliminary investigations confirmed a critical modality gap: while MLLMs excel at high-level semantic understanding, they are not optimized for generating low-level, spatially coherent geometric data. Direct generation often results in distorted skeletons that fail to capture the nuances of key motions, making them unsuitable as a reliable guidance signal.
To address this issue, DemoChain introduces a more robust distill-and-purify strategy. Instead of forcing a single model to cross the modality gap, we strategically decompose the problem. We first distill the MLLM's abstract motion comprehension into a high-quality textual representation. Then, we leverage a diffusion-based image proxy to visualize this plan, followed by a purification step that filters out all visual details, retaining only the essential geometric structure. This process effectively translates abstract knowledge into explicit guidance without suffering from the distortions of direct generation. Finally, the skeleton sequence are used to provide explicit guidance for multi-action human video generation.

As shown in Fig.\ref{fig2:method}, our pipeline consists of three main steps. Stage 1: Action Planning, implemented by the Key Motion Reasoning module. This stage operates purely in the semantic domain. It takes a user prompt and leverages MLLM reasoning to produce a fine-grained, structured text detailing the sequence of motions. Stage 2: Guidance Translation, handled by the Motion Prior Visualization module. This crucial stage bridges the semantic and geometric domains. It takes the text from Stage 1 and, through our visualize-and-purify process, translates it into a dense, continuous skeleton sequence that serves as explicit spatiotemporal guidance. Stage 3: Visual Rendering, performed by Multi-Action Human Video Generation. Functioning as a guided renderer, this final stage takes the reference image and the skeleton guidance to synthesize a photorealistic video that is consistent in appearance and faithful to the planned motions.

\subsection{Key Motion Reasoning}
Given a multi-action prompt $P_{inp} = \{A_1, A_2, \dots, A_{K}\}$ from the user, Our goal is to first extract the key actions from prompt $P_{inp}$ with an MLLM, and then use MLLM's motion prior knowledge to expand each key action into multiple specific steps required to complete the action, forming a structured action description sequence $P_f = \{a_1, a_2, \dots, a_{n}\}$. Formally, this process is defined as a mapping:
\begin{equation}
\label{eq:1-1}
       P_f = M_\theta(P_{inp})
\end{equation}
$\theta$ denotes the parameters of the MLLM, and $M$ is the  inference function. In our implementation, we use the GPT-4o~\cite{gpt4o}. We utilize three carefully curated in-context examples during inference. This specific configuration is chosen to strike an optimal balance, ensuring strict output formatting and high physical realism while preventing unnecessary computational overhead and context window saturation.


 To elicit precise and structured reasoning, we employ an in-context learning strategy. We first provide a task instruction prompt denoted as $[I]$ so that the model can understand the task within our problem. In addition, to ensure accurate identification of key actions and precise action descriptions, we follow the existing work~\cite{Wang_Duan_Wang_Li_Xian_Yin_Rong_Xiong_Caldwell,Li_Sreenivasan_Giannou_Papailiopoulos_Oymak_2023} and adopt an in-context learning approach, providing context examples $[E]$ about the characters in the form of Q\&A pairs. In other words, we do not fine-tune a separate MLLM checkpoint for this task. Instead, we use some input-output example prompts to demonstrate the task to the MLLM and adjust the input-output format of the task, thereby guiding the MLLM's reasoning process. The final part of the prompt, denoted as $[P]$, contains information specific to the current task instance. Inspired by the standard design of Chain-of-Thought inference, it also includes a handcrafted trigger phrase: \textit{“Let's think step by step”}, to activate CoT-style reasoning within the MLLM. The final constructed prompt $P_s$ is as follows:

\begin{equation}
\label{eq:1-2}
       P_s = \text{“[I][E][P]”}.
\end{equation}

The language model then takes $P_s$ as input and outputs the structured text $P_f$ as:
\begin{equation}
\label{eq:1-3}
       P_f = M(P_s) = [a_i]_{i=1}^{n},
\end{equation}
where $a_i$ denotes the detailed description of the action and M denotes the MLLM. In this way, the implicit knowledge of action understanding in GPT-4o~\cite{gpt4o} is distilled into discrete textual priors, thus forming the Motion-Chain in textual space, which provides explicit and fine-grained control signals for subsequent skeleton sequence generation.
\subsection{Motion Prior Visualization}
In the Motion Prior Visualization module our goal is to translate the Motion-Chain from textual space to visual space, that is to generate a continuous and smooth skeleton sequence $S$ which is semantically aligned with $P_f$, starting from a single user-provided reference image $I_0$ without any additional training:
\begin{equation}
\label{eq:2-1}
       S = \{ S_t \in \mathbb{R}^{J \times 3} \}_{t=0}^{T},
\end{equation}
where $J=17$ denotes the number of joints in the OpenPose format and $T$ is the total number of video frames.

\subsubsection{Step 1: Key Skeleton Generation}
Since directly generating the complete skeleton sequence often suffers from structural distortion, we first generate keyframe skeletons. For each action description $a_i$, we use diffusion-based image generation model $G$ (e.g. FLUX.1 Kontext~\cite{Kontext}) to generate an intermediate frame:
\begin{equation}
\label{eq:2-2}
       I_i = G(I_0, a_i), \quad i = 1, \dots,n.
\end{equation}
After that, we employ a skeleton extraction Model $E$ (e.g. DWPose~\cite{yang2023dwpose}) to extract the keyframe skeletons from these intermediate images:
\begin{equation}
\label{eq:2-2}
       S^{\text{key}}_i = E(I_i).
\end{equation}

\subsubsection{Step 2: Skeleton Interpolation}
The sequence $S$ is completed in the temporal domain using linear interpolation followed by Gaussian smoothing:
\begin{equation}
\label{eq:2-3}
       S_t = \text{Interp}(S^{\text{key}}_i, S^{\text{key}}_{i+1}, \tau) * \mathcal{K}_\sigma,
\end{equation}
where
\begin{equation}
\label{eq:2-4}
       \tau = \frac{t - t_i}{t_{i+1} - t_i} \in [0, 1],
\end{equation}
and $\mathcal{K}_\sigma$ is a Gaussian kernel with variance $\sigma = 1$, used to ensure smooth and natural transitions during interpolation.

At this point, the generated skeleton sequence can be directly used as an explicit control for video generation, enabling multi-action and long-duration human animation.

\subsection{Multi-Action Human Video Generation}
After obtaining the continuous skeleton sequence $S$, our goal is to generate a temporally consistent long-form multi-action video under zero-shot conditions by fusing the reference image $I_{ref}$ with the skeleton sequence $S$, ensuring consistency in background and character appearance.

To achieve this, we adopt a pre-trained Image-to-Video (I2V) diffusion model, denoted as $\mathcal{D}_{\phi}$, and integrate a lightweight Pose-LoRA $\Delta W_{\theta}$ obtained directly from the open-source UniAnimate ~\cite{wang2025unianimate} as an off-the-shelf, pre-trained component. Crucially, this ensures our entire pipeline remains training-free. Since the skeletal guidance generated by our image proxy inherently possesses the correct spatial perspective and scale aligned with the reference image, this pre-trained adapter can efficiently enforce precise motion control. It functions as a strict spatial constraint, thereby allowing the primary diffusion model to focus entirely on preserving character identity and background details without degrading visual consistency or requiring any task-specific fine-tuning.

The denoising process at each time step $t$ is conditioned on the user's text prompt, $c_{\text{text}}$ and steered by the corresponding skeleton frame $S_t$. The modified noise prediction network $\epsilon_\theta$, is formulated as the sum of the base model's prediction and the LoRA's guidance-based offset:
\begin{equation}
\label{eq:mahvg_denoising}
    \epsilon_\theta(z_t, t, c_{\text{text}}, S_t) = \mathcal{D}_\phi(z_t, t, c_{\text{text}}) + \Delta W_\theta(z_t, S_t),
\end{equation}
where $z_t$ is the noisy latent variable. Here, $\mathcal{D}_\phi$ is responsible for generating the primary content and appearance based on the text prompt, while the guidance injection module $\Delta W_\theta$, computes a corrective offset based on the target skeleton $S_t$, steering the denoising trajectory to ensure the generated pose precisely matches the guidance.

Through this iteratively guided denoising process, DemoChain generates the final video. By offloading the complex cognitive tasks of temporal reasoning and motion planning to the preceding stages, our framework allows the I2V model to function as a powerful and specialized renderer. This completes our training-free, decoupled pipeline, which synergistically combines the strengths of MLLMs for planning and diffusion models for synthesis to generate complex, multi-action human videos from simple user prompts.





\section{Experiments}

 \begin{figure*}[!ht]
\centering
  \includegraphics[width=0.9\linewidth]{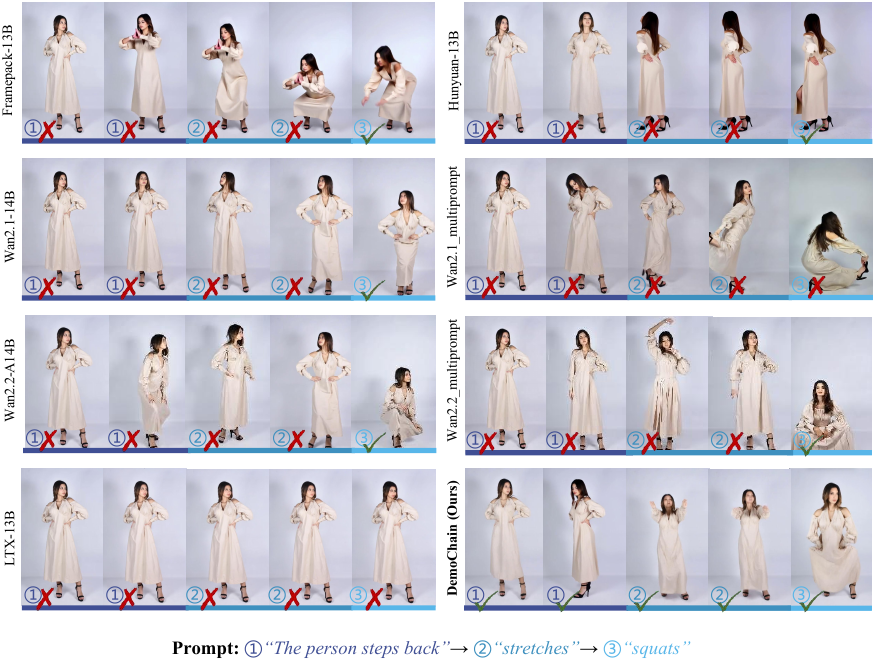}
\caption{Qualitative comparison with baseline models on a three-action sequence.}
\label{fig3:exp}
\end{figure*}

\begin{figure*}[!ht]
\centering
  \includegraphics[width=0.9\linewidth]{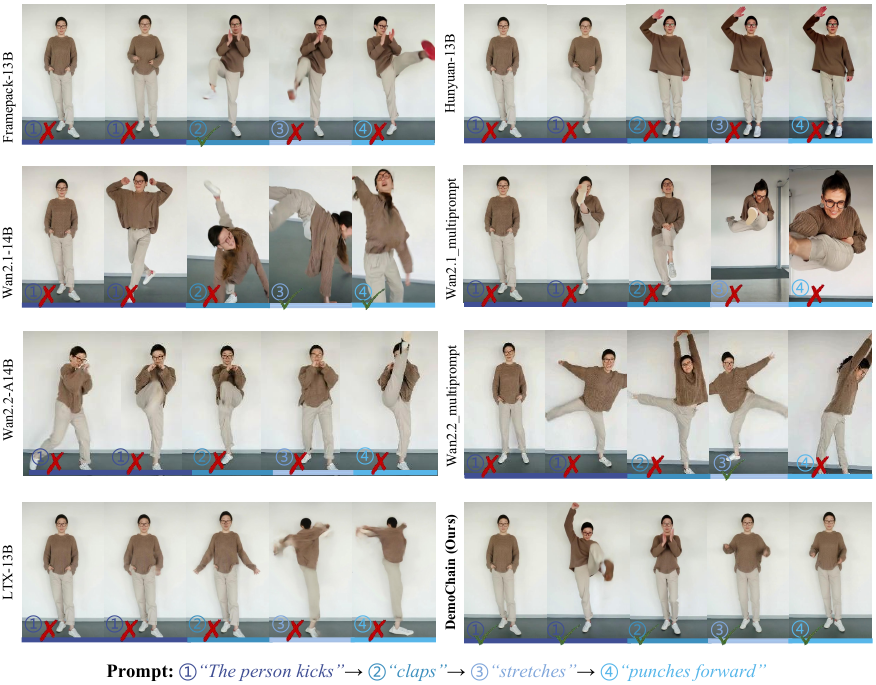}
\caption{Qualitative comparison with baseline models on a four-action sequence.}
\label{fig4:exp2}
\end{figure*}

\begin{figure*}[!ht]
\centering
  \includegraphics[width=0.9\linewidth]{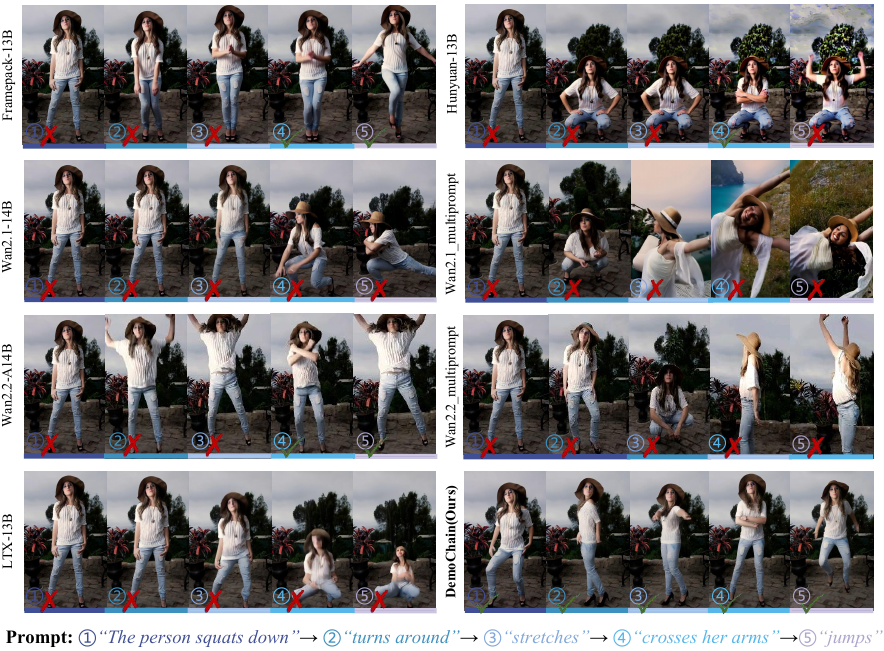}
\caption{Qualitative comparison with baseline models on a five-action sequence. 
  }
\label{fig5:exp3}
\end{figure*}

\begin{table*}[t]
  \small
  \centering
  \caption{\textbf{Comparison results with LLaVA-OV-Chat-72B evaluator.} The best results and the performance gain are \textbf{bolded}. The second-best results are \underline{underlined}. $\dagger$ indicates multi-prompt inference.}
  \begin{tabular}{l|cccc|cc|c}
    \toprule
    \textbf{Model} & \textbf{Two Actions} & \textbf{Three Actions} & \textbf{Four Actions} & \textbf{Five Actions} & \textbf{Easy} & \textbf{Hard} & \textbf{Average} \\
    \midrule
    LTX-Video-13B~\cite{hacohen2024ltx} & 0.219 & 0.115 & 0.102 & 0.074 & 0.167 & 0.088 & 0.128 \\
    HunyuanVideo-13B~\cite{kong2024hunyuanvideo} & 0.307 & 0.212 & 0.176 & 0.132 & 0.260 & 0.154 & 0.207 \\
    Framepack-13B~\cite{framepack} & 0.312 & 0.204 & 0.193 & 0.171 & 0.258 & 0.182 & 0.220 \\
    Wan2.1-14B~\cite{wang2025wan} & 0.402 & 0.236 & 0.226 & 0.143 & 0.319 & 0.185 & 0.252 \\
    Wan2.1-14B$\dagger$~\cite{wang2025wan} & 0.417 & 0.248 & 0.235 & 0.192 & 0.333 & 0.214 & 0.274 \\
    Wan2.2-A14B~\cite{wan2025} & 0.446 & 0.245 & \underline{0.243} & 0.178 & 0.346 & 0.211 & 0.279 \\
    Wan2.2-A14B$\dagger$~\cite{wan2025} & \underline{0.475} & \underline{0.262} & 0.224 & \underline{0.235} & \underline{0.369} & \underline{0.230} & \underline{0.300} \\
    \textbf{DemoChain(Ours)} & \textbf{0.486} & \textbf{0.308} & \textbf{0.293} & \textbf{0.246} & \textbf{0.397} & \textbf{0.270} & \textbf{0.334} \\
    \bottomrule
  \end{tabular}
  \label{tab:llava_result}
\end{table*}
\begin{table*}[t]
  \small
  \centering
  \caption{\textbf{Comparison results with GPT-4o evaluator.} The best results and the performance gain are \textbf{bolded}. The second-best results are \underline{underlined}. $\dagger$ indicates multi-prompt inference.}
  \begin{tabular}{l|cccc|cc|c}
    \toprule
    \textbf{Model} & \textbf{Two Actions} & \textbf{Three Actions} & \textbf{Four Actions} & \textbf{Five Actions} & \textbf{Easy} & \textbf{Hard} & \textbf{Average} \\
    \midrule
    LTX-Video-13B~\cite{hacohen2024ltx} & 0.195 & 0.090 & 0.106 & 0.054 & 0.143 & 0.080 & 0.112 \\
    HunyuanVideo-13B~\cite{kong2024hunyuanvideo} & 0.242 & 0.195 & 0.163 & 0.106 & 0.219 & 0.135 & 0.177 \\
    Framepack-13B~\cite{framepack} & 0.266 & 0.189 & 0.182 & 0.145 & 0.228 & 0.164 & 0.196 \\
    Wan2.1-14B~\cite{wang2025wan} & 0.324 & 0.206 & 0.197 & 0.132 & 0.265 & 0.165 & 0.215 \\
    Wan2.1-14B$\dagger$~\cite{wang2025wan} & 0.336 & 0.223 & 0.214 & 0.184 & 0.280 & \underline{0.199} & 0.240\\
    Wan2.2-A14B~\cite{wan2025} & 0.355 & 0.228 & \underline{0.216} & 0.163 & 0.292 & 0.190 & 0.241 \\
    Wan2.2-A14B$\dagger$~\cite{wan2025} & \underline{0.379} & \underline{0.241} & 0.213 & \underline{0.186} & \underline{0.310} & \underline{0.199} & \underline{0.255} \\
    \textbf{DemoChain(Ours)} & \textbf{0.414} & \textbf{0.272} & \textbf{0.251}  & \textbf{0.219} & \textbf{0.343} & \textbf{0.235} & \textbf{0.289} \\
    \bottomrule
  \end{tabular}
  \label{tab:gpt4o_result}
\end{table*}

\begin{table*}[h]
  \small
  \centering
  \caption{\textbf{Comparison results with Gemini3-Pro evaluator.} The best results and the performance gain are \textbf{bolded}. The second-best results are \underline{underlined}. $\dagger$ indicates multi-prompt inference.}
  \begin{tabular}{l|cccc|cc|c}
    \toprule
    \textbf{Model} & \textbf{Two Actions} & \textbf{Three Actions} & \textbf{Four Actions} & \textbf{Five Actions} & \textbf{Easy} & \textbf{Hard} & \textbf{Average} \\
    \midrule
    LTX-Video-13B~\cite{hacohen2024ltx} & 0.235 & 0.132 & 0.092 & 0.045 & 0.184 & 0.069 & 0.127 \\
    HunyuanVideo-13B~\cite{kong2024hunyuanvideo} & 0.268 & 0.235 & 0.146 & 0.112 & 0.252 & 0.129 & 0.191 \\
    Framepack-13B~\cite{framepack} & 0.290 & 0.174 & 0.184 & 0.152 & 0.232 & 0.168 & 0.200 \\
    Wan2.1-14B~\cite{wang2025wan} & 0.376 & 0.213 & 0.204 & 0.114 & 0.295 & 0.159 & 0.227 \\
    Wan2.1-14B$\dagger$~\cite{wang2025wan} & 0.354 & \underline{0.264} & 0.235 & \underline{0.196} & 0.309 & \underline{0.216} & 0.263\\
    Wan2.2-A14B~\cite{wan2025} & 0.421 & 0.256 & \underline{0.236} & 0.165 & 0.339 & 0.201 & \underline{0.270} \\
    Wan2.2-A14B$\dagger$~\cite{wan2025} & \underline{0.434} & 0.254 & 0.208 & 0.172 & \underline{0.344} & 0.190 & 0.267 \\
    \textbf{DemoChain(Ours)} & \textbf{0.452} & \textbf{0.284} & \textbf{0.274}  & \textbf{0.235} & \textbf{0.368} & \textbf{0.255} & \textbf{0.312} \\
    \bottomrule
  \end{tabular}
  \label{tab:Gemini3_Pro_result}
\end{table*}

\begin{table*}[t]
  \small
  \centering
  \caption{\textbf{Comparison on General Video Evaluation Metrics.} The best results and performance gains are \textbf{bolded}, while the second-best results are \underline{underlined}. $\dagger$ indicates multi-prompt inference.}
  \begin{tabular}{l|ccccc|c}
    \toprule
    \textbf{Model} & \textbf{Mot. Smoo.} & \textbf{Subj. Cons.} & \textbf{Back. Cons.} & \textbf{Dyn. Deg.} & \textbf{Temp. Flick.} & \textbf{Average} \\
    \midrule
    LTX-Video-13B~\cite{hacohen2024ltx} & 0.984 & 0.886 & 0.892 & 0.765 & 0.966 & 0.899 \\
    HunyuanVideo-13B~\cite{kong2024hunyuanvideo} & 0.983 & 0.892 & 0.896 & 0.814 & 0.974 & 0.912 \\
    Framepack-13B~\cite{framepack} & 0.985 & 0.889 & 0.900 & 0.839 & 0.973 & 0.917 \\
    Wan2.1-14B~\cite{wang2025wan} & \underline{0.992} & 0.909 & 0.915 & \underline{0.907} & 0.987 & 0.942 \\
    Wan2.1-14B$\dagger$~\cite{wang2025wan} & \textbf{0.995} & 0.857 & 0.910 & 0.884 & \textbf{0.992} & 0.928  \\
    Wan2.2-A14B~\cite{wan2025} & 0.989 & \underline{0.916} & \underline{0.917} & \textbf{0.919} & \underline{0.990} & \underline{0.946} \\
    Wan2.2-A14B$\dagger$~\cite{wan2025} & 0.984 & 0.892 & 0.906 & 0.904 & 0.979 & 0.933 \\
    \textbf{DemoChain (Ours)} & 0.990 & \textbf{0.937} & \textbf{0.931} & 0.892 & 0.984 & \textbf{0.947} \\
    \bottomrule
  \end{tabular}
  \label{tab:vbench}
\end{table*}

\subsection{Evaluation Benchmarks and Metrics.} 
\subsubsection{MAHA Benchmark} 
To evaluate performance on complex, compositional human motion generation, a dedicated benchmark is essential. Since there is currently no publicly available dataset for evaluating multi-action human video generation, we construct an open-source benchmark named Multi-Action Human Animation (MAHA) to better assess the diversity and accuracy of human motions in generated videos. The construction process involved two stages. First, we collect a diverse set of 60 high-resolution, full-body character images from publicly available sources, ensuring variety in appearance and background. Second, for each image, we employ the advanced reasoning capabilities of GPT-4o~\cite{gpt4o} to generate a series of plausible multi-action prompts. To systematically assess a model's compositional capabilities, we generate prompts of increasing complexity, containing sequences of two, three, four and five distinct actions. This process resulted in a comprehensive evaluation set of 240 unique image-prompt pairs, specifically designed to test a model's ability to maintain temporal coherence and execute compound instructions. MAHA provides a standardized and challenging testbed for the future development of multi-action human video generation models.


\subsubsection{Evaluation Metrics}
 To focus on the challenge of multi-action in video generation, following StoryEval~\cite{storyeval}, we adopt an evaluation approach that leverages GPT-4o~\cite{gpt4o} and LLaVA~\cite{li2024llava} for evaluation. For each multi-action prompt, we first use GPT-4o to parse it into a structured list of individual sub-actions. The generated video and the decomposed action list are then presented to two state-of-the-art VLMs, GPT-4o and LLaVA. The VLMs are prompted to analyze the video and determine the completion status of each sub-action. For the sake of strict verification, if the completion rate is below 50\%, the score is directly counted as zero. 
 In addition to semantic correctness, we also assess the overall quality and consistency of the generated videos. To this end, we supplement our primary metric with established benchmarks from the VBench suite~\cite{huang2023vbench}. 
 Moreover, since assessing the perceptual quality of animated humans is itself a non-trivial problem~\cite{imitator2025}, we further complement automatic scores with a comprehensive human user study to evaluate motion fidelity and visual quality that current metrics may not fully capture.
 Specifically, we adopt metrics that quantitatively evaluate subject consistency, motion smoothness, dynamic degree, background consistency and temporal flickering. These metrics provide crucial insights into a model's ability to maintain a stable identity and environment while producing smooth, artifact-free motion, complementing the action-level assessment from our VLM protocol.

\subsection{Experimental Setup}
\subsubsection{Implementation Details} In the Key Motion Reasoning module, we utilize the MLLM
GPT-4o~\cite{gpt4o} for motion prior reasoning. In the Motion Prior Visualization module, FLUX.1 Kontext~\cite{Kontext} serves as the foundational model for physical motion prior visualization. Since this module only needs to produce skeleton representations of key actions rather than fully detailed images, we optimize computational efficiency by reducing the default sampling steps from 50 to 20. Subsequently, we employ DWPose~\cite{yang2023dwpose} to extract the corresponding human skeleton from each image. Finally, in the Multi-Action Human Video Generation module, we employ Wan-2.1-14B~\cite{wang2025wan} integrated with pose-guided LoRA~\cite{wang2025unianimate} to achieve skeleton-guided video generation.

 \subsubsection{Baseline Models}In order to verify the effectiveness of our framework, we evaluate our method on the MAHA benchmark against state-of-the-art approaches. The compared methods include: (1) advanced I2V generation models: Wan2.1~\cite{wang2025wan}, HunyuanVideo~\cite{kong2024hunyuanvideo}, Framepack~\cite{framepack}, LTX-Video~\cite{hacohen2024ltx} and Wan2.2~\cite{wan2025}; (2) Multi-prompt-based multi-action video generation: using Wan2.1-14B and Wan2.2-A14B as base models, the multi-action prompt is first split into multiple prompts containing individual actions and then use Wan2.1-14B and Wan2.2-A14B for video generation.

To systematically evaluate the capability of generation models in handling varying degrees of complexity, we categorize the evaluation prompts into two distinct difficulty levels. The easy category consists of prompts containing two to three sequentially straightforward daily actions. Conversely, the hard category encompasses complex sequences involving four to five actions, as well as prompts requiring challenging physical transitions or intense spatial movements. This evaluation protocol allows for a more granular analysis of model robustness when faced with escalating kinematic complexity.

\subsection{Experimental Results}
\subsubsection{Qualitative Results}
We provide a comprehensive qualitative analysis to visually demonstrate the superiority of our proposed paradigm. The results, showcased in Fig. \ref{fig3:exp}, Fig. \ref{fig4:exp2}, and Fig. \ref{fig5:exp3}, compare DemoChain against baseline models on challenging prompts involving three, four, and five sequential actions, respectively. 

A consistent pattern of failure is evident across the baseline methods, which we attribute to the inherent limitations of their monolithic architectures. State-of-the-art I2V models like Wan2.2-A14B, Wan2.1-14B, Hunyuan-13B and Framepack-13B, which attempt to interpret the entire multi-action prompt in a single end-to-end process, often suffer from semantic collapse. As shown in the figures, these models might perform one or two actions from the multi-action prompt, but they tend to ignore, blend and confuse subsequent instructions, resulting in an incomplete and illogical motion sequence. The multi-prompt-based approach, while attempting to serialize the task, suffers from compounding errors. That is, any inconsistencies in subject or background identity from an earlier generated segment are carried over and often exacerbated in subsequent iterations, leading to jarring transitions, inconsistent character appearance and background drift between the independently generated action clips.

In contrast, DemoChain demonstrates robust and accurate performance across all levels of complexity. This success is a direct result of our decoupled, plan-and-render paradigm. The Action Planning stage first creates an explicit and correct semantic Motion-Chain of all actions required by the prompt. The subsequent Guidance Translation and Visual Rendering stages then translate the Motion-Chain from textual space to visual space. This allows DemoChain to preserve character and background identity flawlessly while rendering each distinct action in the correct order—from the simpler three-action sequence to the highly complex five-action challenge.
\subsubsection{Quantitative Results} 
We conduct a comprehensive quantitative evaluation to assess the performance of DemoChain against state of the art baselines. The results are analyzed from two primary perspectives. First, semantic correctness using vision language evaluators. Second, overall video quality and temporal stability using general and specialized metrics.

\textbf{Action Completion Rate.} As detailed in Tab. \ref{tab:llava_result}, Tab. \ref{tab:gpt4o_result} and Tab. \ref{tab:Gemini3_Pro_result}, DemoChain significantly outperforms all baseline methods in semantic correctness as judged by both the LLaVA-OV-Chat-72B, GPT-4o, and Gemini3-Pro evaluators. Our method consistently achieves the highest action completion rate across all levels of complexity, from two action to challenging five action sequences, and across both Easy and Hard prompt categories. Notably, under the GPT-4o evaluation, DemoChain achieves an average score of 0.289, marking a 13.33 percent relative improvement over the strongest Wan2.2-A14B multi-prompt baseline. This demonstrates the superior ability of our planning stage to correctly interpret and decompose complex prompts.

\textbf{General Video Quality and Consistency.} Beyond semantic correctness, we evaluate perceptual quality and temporal stability using a suite of standard video metrics with results presented in Tab. \ref{tab:vbench}. We find that while the base model Wan2.1 performs strongly on metrics like motion smoothness and dynamic degree, DemoChain achieves the highest scores in subject consistency and background consistency. This highlights a key advantage of our paradigm. By providing a globally coherent plan via the skeleton sequence, DemoChain enhances the ability of the model to maintain a stable identity for the character and environment throughout a long and complex motion sequence. 

Achieving the highest overall average score on general video evaluation metrics confirms that our decoupled framework successfully preserves the foundational visual fidelity of the base model. Beyond merely maintaining high general video quality, the core strength of our method lies in its exceptional capability to generate highly accurate and structurally complete multi action sequences. This significant improvement in semantic completeness is validated by the targeted quantitative results in Tab. \ref{tab:llava_result} and Tab. \ref{tab:gpt4o_result}, alongside the human preferences demonstrated in the user study in Fig. \ref{fig5:user-study}.

\begin{table}[htbp]
\centering
\caption{\textbf{Quantitative evaluation of visual quality and temporal stability.}}
\label{tab:video_quality}
\begin{tabular}{lccc}
\toprule
\textbf{Method} & \textbf{FID $\downarrow$} & \textbf{FVD $\downarrow$} & \textbf{LPIPS $\downarrow$} \\ \midrule
Wan2.1-14B~\cite{wang2025wan} & 24.65 & 374.58 & 0.25 \\
Wan2.2-A14B~\cite{wan2025} & 22.71 & 342.19 & 0.23 \\
Framepack-13B~\cite{framepack} & 26.58 & 419.53 & 0.28 \\
HunyuanVideo-13B~\cite{kong2024hunyuanvideo} & 35.73 & 358.64 & 0.24 \\
LTX-Video-13B~\cite{hacohen2024ltx} & 28.64 & 391.48 & 0.31\\
\textbf{DemoChain (Ours)} & \textbf{20.16} & \textbf{324.57} & \textbf{0.21}\\
\bottomrule
\end{tabular}
\end{table}

\textbf{Advanced Visual Quality and Temporal Stability.} To provide a more comprehensive analysis of the generated videos beyond basic benchmark scores, we quantitatively evaluate visual quality and temporal stability using three specialized metrics. We employ Frechet Video Distance (FVD) to measure the overall spatiotemporal feature distribution gap between generated and real videos. To explicitly quantify single frame visual fidelity, we calculate the Frechet Inception Distance (FID). Additionally, we utilize the Learned Perceptual Image Patch Similarity (LPIPS) metric to assess perceptual consistency and resistance to temporal flickering.

The evaluation results are summarized in Tab. \ref{tab:video_quality}. DemoChain achieves the lowest Frechet Video Distance score of 324.57, indicating superior comprehensive video quality compared to the baseline models. Regarding visual fidelity, our method achieves a highly competitive Frechet Inception Distance of 20.16. Furthermore, the LPIPS score of 0.21 confirms that our decoupled generation paradigm and continuous skeletal guidance effectively prevent sudden appearance shifts, thereby strictly preserving the perceptual quality of the reference image throughout the entire motion sequence.


\begin{figure}[h]
\centering
  \includegraphics[width=1.0\linewidth]{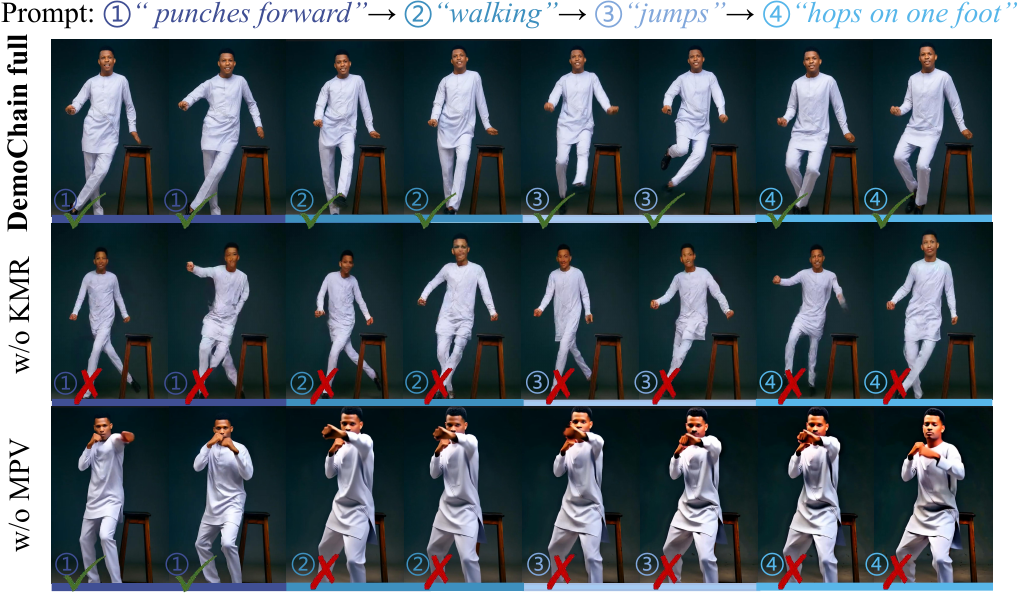}
\caption{Visualization of effect on KMR and MPV.}
\label{fig4:ablation}
\end{figure}

\begin{table}[!ht]
  \centering
  \caption{\textbf{Effect of KMR and MPV with LLaVA-OV-Chat-72B and GPT-4o evaluators.} KMR denotes the Key Motion Reasoning and MPV denotes the Motion Prior Visualization.}
  \resizebox{\linewidth}{!}{
    \begin{tabular}{l|cc|c}
    \toprule
    \textbf{Model} & \textbf{Easy} & \textbf{Hard} & \textbf{Average} \\
    \midrule
    \textbf{\textit{LLaVA-OV-Chat-72B evaluator}} \\
    \midrule
    DemoChain (w/o KMR) & 0.354  & 0.238  & 0.296 \\
    DemoChain (w/o MPV) & 0.215  & 0.122  & 0.169 \\
    DemoChain (full) & \textbf{0.397}  & \textbf{0.270}  & \textbf{0.334} \\
    \midrule
    \textbf{\textit{GPT-4o evaluator}} \\
    \midrule
    DemoChain (w/o KMR) & 0.317  & 0.206 & 0.262 \\
    DemoChain (w/o MPV) & 0.186  & 0.102  & 0.144 \\
    DemoChain (full) & \textbf{0.343}  & \textbf{0.235}  & \textbf{0.289} \\
    \bottomrule
  \end{tabular}
  }
  \label{tab:ablation}
\end{table}

\subsection{Model Analysis}

\subsubsection{Effect of Key Motion Reasoning and Motion Prior Visualization} We conduct a series of studies to validate the necessity of the key components within our decoupled paradigm. Specifically, we evaluate the individual contributions of the Action Planning stage (implemented by the KMR module) and the Guidance Translation stage (implemented by the MPV module). The quantitative and qualitative results are presented in Tab. \ref{tab:ablation} and Fig. \ref{fig4:ablation}, respectively.

For the experiment on Key Motion Reasoning module, we bypass our two-step distill-and-purify process. We remove the KMR module and instead task the MLLM with directly generating the skeleton sequence in a JSON format from the user's prompt. As shown in Tab. \ref{tab:ablation}, this leads to a significant drop in performance. The qualitative results in Fig. \ref{fig4:ablation} reveal that the generated motion is heavily distorted, with unnatural limb movements and severe ghosting artifacts. This failure confirms the modality gap, while MLLMs excel at high-level semantic reasoning, they are ill-suited for generating precise, low-level geometric data, making this approach unreliable.

For the experiment on Motion Prior Visualization module, we remove the MPV module, which serves as the bridge between planning and rendering. The fine-grained text from the KMR module is fed directly to the I2V model as an amplified text prompt, but without any explicit geometric guidance. This configuration results in even more severe performance degradation, as shown in Tab. \ref{tab:ablation} and in Fig. \ref{fig4:ablation}. The model correctly performs the first action but completely ignoring all subsequent commands. This demonstrates that even a perfect semantic plan is insufficient to steer a monolithic renderer. Without the explicit, frame-by-frame geometric constraints provided by the translated skeleton sequence, the I2V model quickly succumbs to semantic confusion and fails to execute the multi-action sequence.

In conclusion, these studies demonstrate that both the Action Planning and Guidance Translation stages are indispensable. The framework must first leverage the MLLM for high-level semantic planning and then translate that abstract plan into concrete, geometric guidance. Only through the synergistic combination of these two decoupled stages can DemoChain achieve precise, multi-action control while preserving the visual coherence of the final rendered video.

\begin{table}[!ht]
  \centering
  \caption{\textbf{Influence of fine-grained description action numbers with LLaVA-OV-Chat-72B and GPT-4o evaluators.} k means Action numbers.}
  \resizebox{\linewidth}{!}{
    \begin{tabular}{l|cc|c}
    \toprule
    \textbf{Model} & \textbf{Easy} & \textbf{Hard} & \textbf{Average} \\
    \midrule
    \textbf{\textit{LLaVA-OV-Chat-72B evaluator}} \\
    \midrule
    K=5 & 0.362 & 0.249 & 0.306 \\
    \textbf{K=10} & \textbf{0.397} & \textbf{0.270} & \textbf{0.334} \\
    K=20 & 0.375 & 0.264 & 0.320\\
    \midrule
    \textbf{\textit{GPT-4o evaluator}} \\
    \midrule
    K=5 & 0.329 & 0.206 & 0.268\\
    \textbf{K=10 }& \textbf{0.343} & \textbf{0.235} & \textbf{0.289} \\
    K=20 & 0.340 & 0.224 & 0.282 \\
    \bottomrule
  \end{tabular}
  }
  \label{tab:ablation_num_action}
\end{table}

\subsubsection{Influence of Fine-grained Description Action Numbers}
We investigate the influence of fine-grained description action numbers on final generation quality. Specifically, we control the number of intermediate action descriptions, denoted by K, that our Key Motion Reasoning module distills for each key action in a prompt. We test three levels of granularity: K=5 (coarse), K=10 (medium) and K=20 (fine-grained).

The results, presented in Tab. \ref{tab:ablation_num_action}, reveal a consistent trend across both the LLaVA and GPT-4o evaluators. Performance is not monotonic with K, instead, it peaks at K=10 and decreases for both smaller and larger values. We find that this is because when K is too small (K=5), the semantic leap between consecutive descriptions is too large, resulting in coarser and less accurate motion interpolation in the Motion Prior Visualization module. Conversely, when K is too large (K=20), the MLLM may introduce semantic drift or redundant details, adding noise to the guidance signal without contributing meaningful motion information. The value K=10 strikes the optimal balance, providing sufficient detail for smooth guidance translation without introducing unnecessary complexity. Based on this finding, we set K=10 as the default hyperparameter for all other experiments.

\begin{table}[htbp]
\centering
\caption{\textbf{Ablation study on skeleton interpolation strategy.}}
\label{tab:ablation_interpolation}
\begin{tabular}{lccc|c}
\toprule
\textbf{Method} & \textbf{Easy} & \textbf{Hard} & \textbf{Avg} & \textbf{Time} \\ \midrule
w/ full LLM planning & 0.184 & 0.105 & 0.145 & 986s \\
w/ LLM interpolation & 0.316 & 0.198 & 0.257 & 1079s \\
w/ full image proxy & 0.283 & 0.174 & 0.229 & 1935s \\
\textbf{w/ Ours} & \textbf{0.343} & \textbf{0.235} & \textbf{0.289} & \textbf{1048s} \\ \bottomrule
\end{tabular}
\end{table}

\subsubsection{Ablation on Skeleton Interpolation Strategy}
To further validate the necessity and efficiency of our specific architectural design, we conduct a detailed ablation study on the skeleton interpolation strategy. The results are presented in Table \ref{tab:ablation_interpolation}. We compare our proposed method against three alternative strategies.

The full LLM planning variant relies entirely on the language model GPT-4o~\cite{gpt4o} for dense sequence generation, resulting in poor spatial accuracy and the lowest performance score. The full image proxy variant generates every intermediate frame using the image model, which proves computationally prohibitive at 1935 seconds and actually degrades performance due to accumulated generation artifacts. The LLM interpolation variant improves upon full planning but still falls short of a physically constrained approach. Our proposed strategy successfully achieves the highest action completion rate of 0.289 while maintaining a highly efficient inference time of 1048 seconds. This demonstrates that combining sparse image proxy keyframes with deterministic kinematic interpolation is the most optimal and robust solution.

\begin{table}[htbp]
\centering
\caption{\textbf{User study comparison on skeletal plausibility for standard and long sequences.}}
\label{tab:skeletal_plausibility}
\begin{tabular}{lcc}
\toprule
\textbf{Method} & \textbf{MAHA} & \textbf{Long MAHA 30s} \\ \midrule
MotionGPT3 & 71.7\% & 53.3\% \\
\textbf{Ours} & \textbf{92.9\%} & \textbf{86.7\%} \\ \bottomrule
\end{tabular}
\end{table}

\subsubsection{Skeletal Plausibility Analysis}
To evaluate the anatomical correctness and temporal stability of the extracted skeletal guidance, we perform a specialized quantitative study on skeletal plausibility. We extend the MAHA benchmark to include Long\_MAHA, which consists of continuous thirty second skeleton sequences generated for each reference image. A user study is conducted to compare the skeletons produced by our method with those from a standard text to motion baseline. Participants are tasked with assessing whether the skeletal structures maintain natural joint proportions and avoid physical collapse over extended durations.

The quantitative results are summarized in Tab. \ref{tab:skeletal_plausibility}. On the standard MAHA benchmark, our approach achieves a high plausibility score of 92.9 percent, which is significantly better than the 71.7 percent achieved by the MotionGPT3~\cite{zhu2025motiongpt3humanmotionsecond}. More importantly, the advantage of our method becomes even more pronounced on the Long\_MAHA sequences. While the performance of the MotionGPT3 drops sharply to 53.3 percent due to accumulated errors and structural distortion, DemoChain maintains a robust score of 86.7 percent. These results demonstrate that the image proxy strategy inherently preserves correct spatial perspective and remains anatomically stable even for exceptionally long motion sequences.

\begin{figure}[h]
    \centering
    \includegraphics[width=1.0\linewidth]{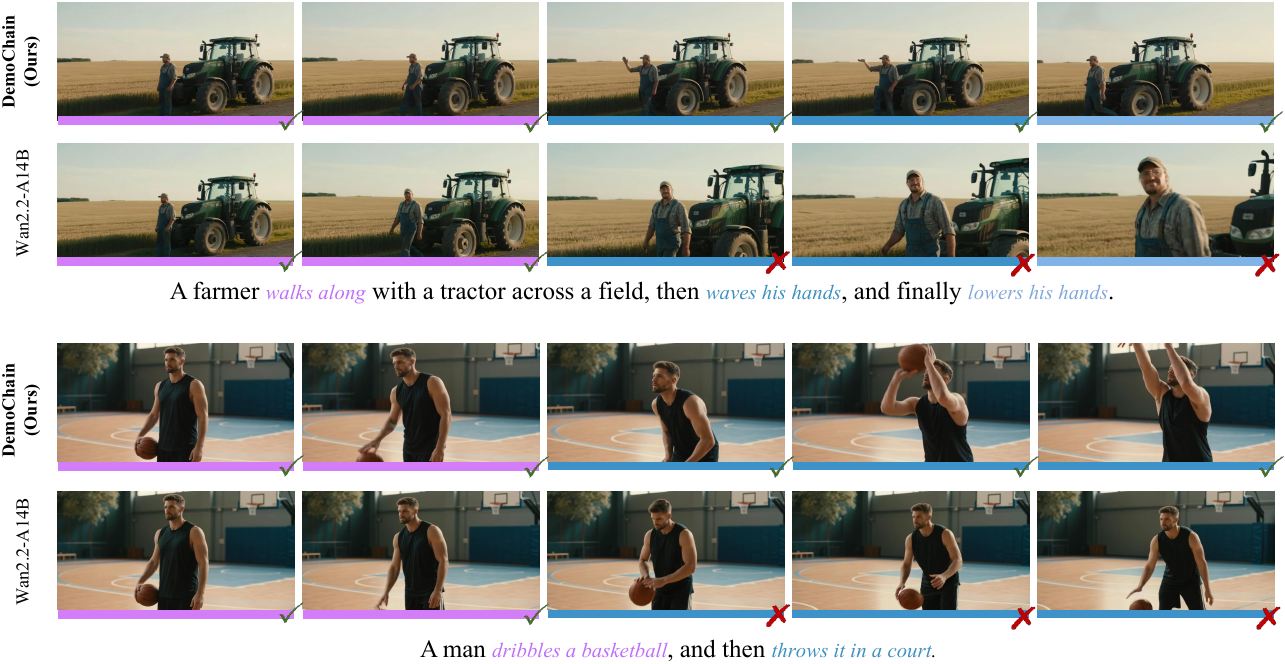}
    \caption{\textbf{StoryEval-Bench I2V qualitative results.}}
    \label{fig:r1-5}
\end{figure}

\begin{table}[h!]
  \centering
  \caption{\textbf{StoryEval-Bench I2V quantitative results (GPT-4o verifier), Human category.}}
  \label{tab:i2v_human}
  \setlength{\tabcolsep}{10pt}
  \begin{tabular}{l c}
    \toprule
    \textbf{Method} & \textbf{GPT-4o} \\
    \midrule
    Framepack-13B & 37.3\% \\
    SkyReels-V2-I2V-14B & 40.5\% \\
    MAGI-1-I2V-24B & 37.2\% \\
    CogVideoX-I2V-5B & 21.0\% \\
    Wan2.1-I2V-14B & 43.8\% \\
    Wan2.2-I2V-A14B & 48.4\% \\
    \textbf{+Ours} & \textbf{54.3\%} \\
    \bottomrule
  \end{tabular}
  \vspace{-1em}
\end{table}

\subsubsection{Robustness in Complex Scenes}
To comprehensively evaluate the robustness of our method in complex and cluttered environments beyond the controlled MAHA benchmark, we extend our evaluation to the StoryEval-Bench\cite{zhang2026ts}. This benchmark features highly diverse in the wild scenes with complex backgrounds. As shown in Tab. \ref{tab:i2v_human} and Fig. \ref{fig:r1-5}, DemoChain achieves a leading score of 54.3 percent in the Human category, significantly outperforming the state of the art Wan2.2 baseline which scores 48.4 percent. This robust performance demonstrates that our decoupled planning and generation paradigm effectively generalizes to complex and cluttered scenes without sacrificing motion accuracy.


\begin{table*}[h!]
\caption{\textbf{Inference latency comparison on a single A800 GPU for different models.} All reported latencies are for a standard $N$-frame sequence. $\dagger$ indicates multi-prompt inference.}
\label{tab:latency_comparison}
\centering
\begin{tabularx}{\linewidth}{l | *{7}{>{\centering\arraybackslash}X}}
\toprule
\textbf{Model} & \textbf{Wan2.1-14B} & \textbf{Wan2.1-14B$\dagger$} & \textbf{Wan2.2-A14B} & \textbf{Wan2.2-A14B$\dagger$} & \textbf{DemoChain (w/o MPV)} & \textbf{DemoChain (w/o KMR)} & \textbf{DemoChain (full)} \\
\midrule
\textbf{Latency (s)} & 945 & 3326 & 886 & 3117 & 949 & 1044 & 1048 \\
\textbf{Peak memory GB} & 46.2 & 46.2 & 40.6 & 40.6 & 40.6 & 40.6 & 46.2 \\
\bottomrule
\end{tabularx}
\vspace{-2mm}
\end{table*}

\subsubsection{Hardware and Memory Requirements}
To comprehensively evaluate the deployment feasibility and computational efficiency of DemoChain, we analyze both the inference latency and peak memory requirements across different models. All experiments are conducted on a single A800 GPU, with the detailed profiling results presented in Table \ref{tab:latency_comparison}.

Crucially, the hardware analysis reveals that our full DemoChain framework requires 46.2 GB of peak memory, which is completely identical to the memory footprint of the underlying Wan2.1-14B baseline. Because our decoupled modules execute sequentially, the lightweight reasoning and proxy generation stages do not inflate the maximum spatial memory bottleneck dictated by the final video diffusion process. This zero extra memory characteristic ensures that DemoChain can be seamlessly deployed on standard hardware setups capable of running foundation models.

Regarding inference time, compared to the standard Wan2.1-14B baseline which takes 945 seconds, our full framework introduces a modest overhead of only 103 seconds. A fine grained breakdown reveals that the majority of this temporal overhead originates from the proxy generation stage, while the initial kinematic reasoning stage adds a negligible 4 seconds. This demonstrates that the improvements in motion accuracy and consistency documented in our main results are achieved with only a marginal increase in computational cost.

Furthermore, our single inference paradigm is substantially more efficient than iterative approaches. While the highly inefficient multi-prompt Wan2.1-14B method demands a staggering 3326 seconds to generate a multi action sequence, DemoChain successfully achieves superior generation in just 1048 seconds, making it over three times faster. Overall, DemoChain offers a highly favorable trade off, delivering state of the art performance while demonstrating an optimal balance of spatial memory preservation and temporal execution efficiency.

\begin{figure*}[h]
\centering
  \includegraphics[width=1.0\linewidth]{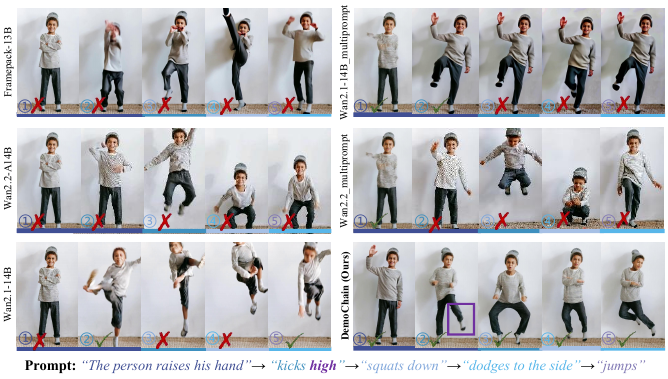}
\caption{Failure Case. While baselines fail to complete the five-action sequence, DemoChain successfully renders all actions. The failure is a subtle one of fidelity, where the model executes a “kick" instead of a "kicks high" (highlighted), pointing to a limitation of the foundational image model.}
\label{failure_case}
\end{figure*}

\subsection{Failure Case Analysis}
While DemoChain demonstrates significant advancements in generating coherent, multi-action sequences, our framework is not without limitations. These typically emerge in scenarios involving prompts that demand highly specific or extreme physical actions, which can challenge the capabilities of the foundational models we employ.

A representative example is presented in Fig.\ref{failure_case}. As shown, the monolithic baseline models suffer from semantic collapse, they execute only one or two actions and then fail completely, producing distorted and unrelated motions. In contrast, our decoupled paradigm allows DemoChain to correctly interpret and execute the entire sequence of five actions in the correct order, a clear improvement over the baselines.
However, a subtle failure exists. While DemoChain correctly performs a “kick", it fails to capture the qualitative modifier “high". The resulting motion is a low kick, not the high kick specified in the prompt. We believe this is due to the fundamental limitations of the text-to-image proxy model used during the Guidance Translation stage. When the image agent is prompted to visualize “kick high", it generates a more common, low-kick pose. This pose is then translated into skeletal guidance, which subsequently directed the final video generation.

In the future, as foundational text-to-image models become more adept at generating nuanced and extreme human poses from textual descriptions, our modular framework will be able to seamlessly integrate these more powerful components. We believe this will address such failure cases, further enhancing the fidelity and complexity of the videos.

\begin{figure}[!t]
\centering
  \includegraphics[width=1.0\linewidth]{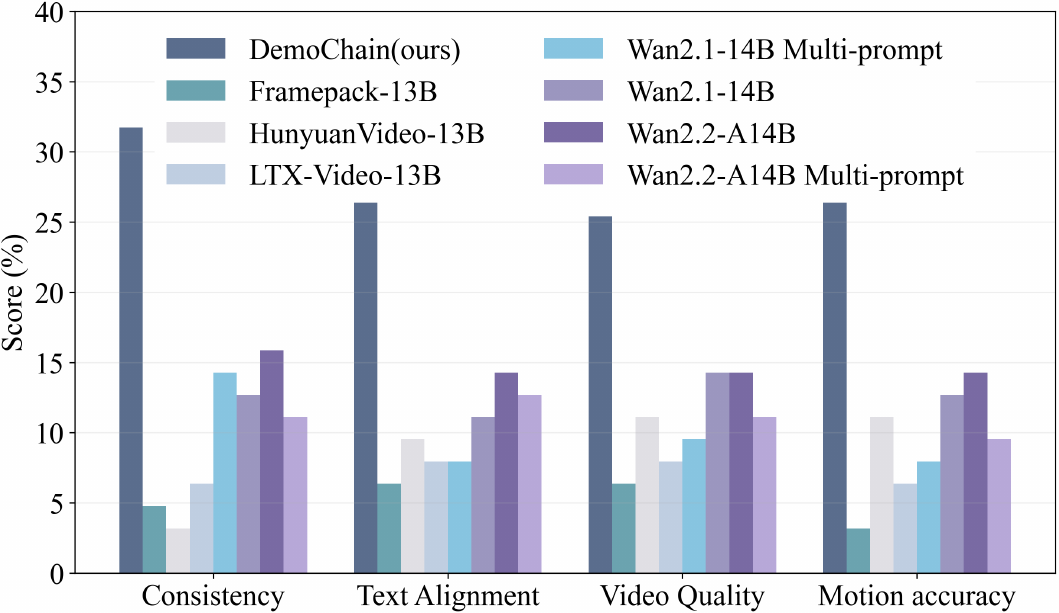}
\caption{User study. The figure shows users' evaluations of the consistency, text alignment, generated video quality and action accuracy of videos generated by DemoChain, state-of-the-art I2V models and other multi-action generation methods.
  }
\label{fig5:user-study}
\end{figure}

\subsection{User Study}
To complement our quantitative metrics and evaluate aspects of perceptual quality that are difficult to capture with automated scores, we conducted a comprehensive user study. We tasked 63 participants with evaluating videos generated by eight different models for 40 diverse multi-action scenarios. The models included DemoChain and seven state-of-the-art baselines: Framepack-13B, HunyuanVideo-13B, LTX-Video-13B, Wan2.1-14B, Wan2.2-A14B and the multi-prompt version of Wan2.1-14B and Wan2.2-A14B. Using a forced ranking scale from 1 (worst) to 8 (best), participants score the videos on four criteria: Consistency (including temporal coherence), Text-Video Alignment, Video Quality and Motion Accuracy. The reported score for each model is the percentage of first-place rankings it receives.

The results, summarized in Fig.\ref{fig5:user-study}, show that users decisively prefer DemoChain over all baseline methods across all four evaluation criteria. The most pronounced advantages of DemoChain are in the categories of Consistency and Motion Accuracy. In the Consistency category, DemoChain achieves a preference score of approximately 32\%, substantially outperforming all competitors and indicating that users find its videos significantly more coherent and stable over time. Similarly, for Motion Accuracy, DemoChain gets a score of around 26\%, confirming its superior ability to correctly execute the specified action sequences as judged by human evaluators. Our method also receives the highest ratings for Text-Video Alignment and Video Quality, demonstrating its well-rounded performance.


\section{Conclusion}

In this work, we address the fundamental challenge of multi-action human video generation, a task where traditional monolithic I2V models often fail due to their entanglement of high-level planning and low-level generation. We introduced DemoChain, a training-free framework that successfully instantiates a novel decoupled, plan-and-render paradigm. By leveraging an MLLM for robust action planning and then translating this semantic Motion-Chain into visual space for a dedicated rendering model, DemoChain achieves state-of-the-art performance. Our extensive experiments, conducted on the newly proposed MAHA benchmark, validate that our approach significantly outperforms existing methods in both action accuracy and spatiotemporal consistency, effectively overcoming the semantic confusion and error accumulation that plague monolithic architectures.

Looking forward, the modular nature of our paradigm presents a path for future advancements. As foundational MLLMs and video diffusion models continue to evolve in their reasoning and generation capabilities, our framework can seamlessly integrate these more powerful components to tackle even more complex scenarios. Furthermore, while the current instantiation of DemoChain operates in a zero-shot, training-free manner using community-available pre-trained adapters, conducting targeted fine-tuning of pose-guided LoRAs specifically tailored for newer foundational backbones represents a highly promising direction to further push the upper bound of motion fidelity. More broadly, we believe the principle of decoupling semantic reasoning from visual synthesis is a promising and generalizable strategy. Furthermore, since our paradigm is modular by design, extending it toward more challenging settings such as multi-person interaction and complex motion composition, by upgrading the MLLM planner to reason about inter-person spatial relations and adopting a multi-subject pose-conditioned renderer, is a promising direction for future work.


\bibliography{tcsvt}
\bibliographystyle{IEEEtran}

\begin{IEEEbiography}[{\includegraphics[width=1in,height=1.25in,clip,keepaspectratio]{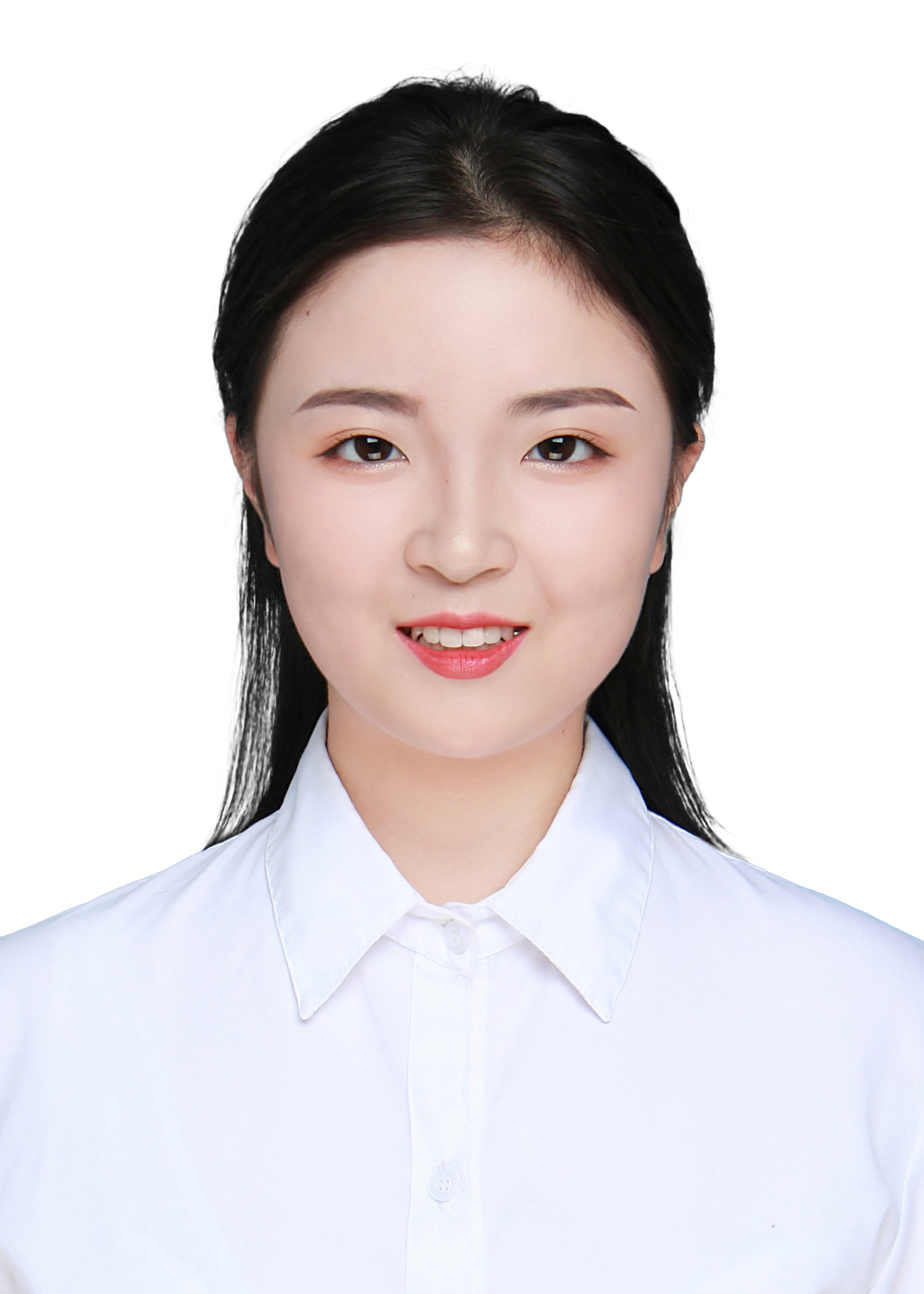}}]{Xuehan Hou} received the B.E. degree from Xi’an Jiaotong University in 2024. She is currently pursuing the M.S. degree in the School of Electronic and Computer Science, Peking University. Her research interests include multimodal large language models, image generation and video generation. 
\end{IEEEbiography}

\begin{IEEEbiography}[{\includegraphics[width=1in,height=1.25in,clip,keepaspectratio]{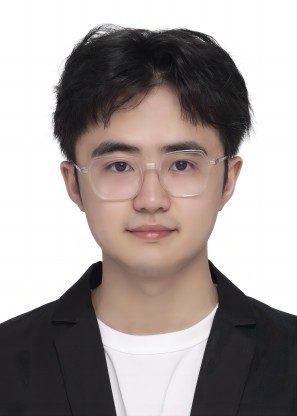}}]{Hongyu Zhang} received the B.S. degree in Software Engineering from the University of Electronic Science and Technology of China, in 2024. He is currently pursuing the M.S. degree in the School of Electronic and Computer Science, Peking University. His research interests span video generation, world model, and AI for science. 
\end{IEEEbiography}

\begin{IEEEbiography}[{\includegraphics[width=1in,height=1.25in,clip,keepaspectratio]{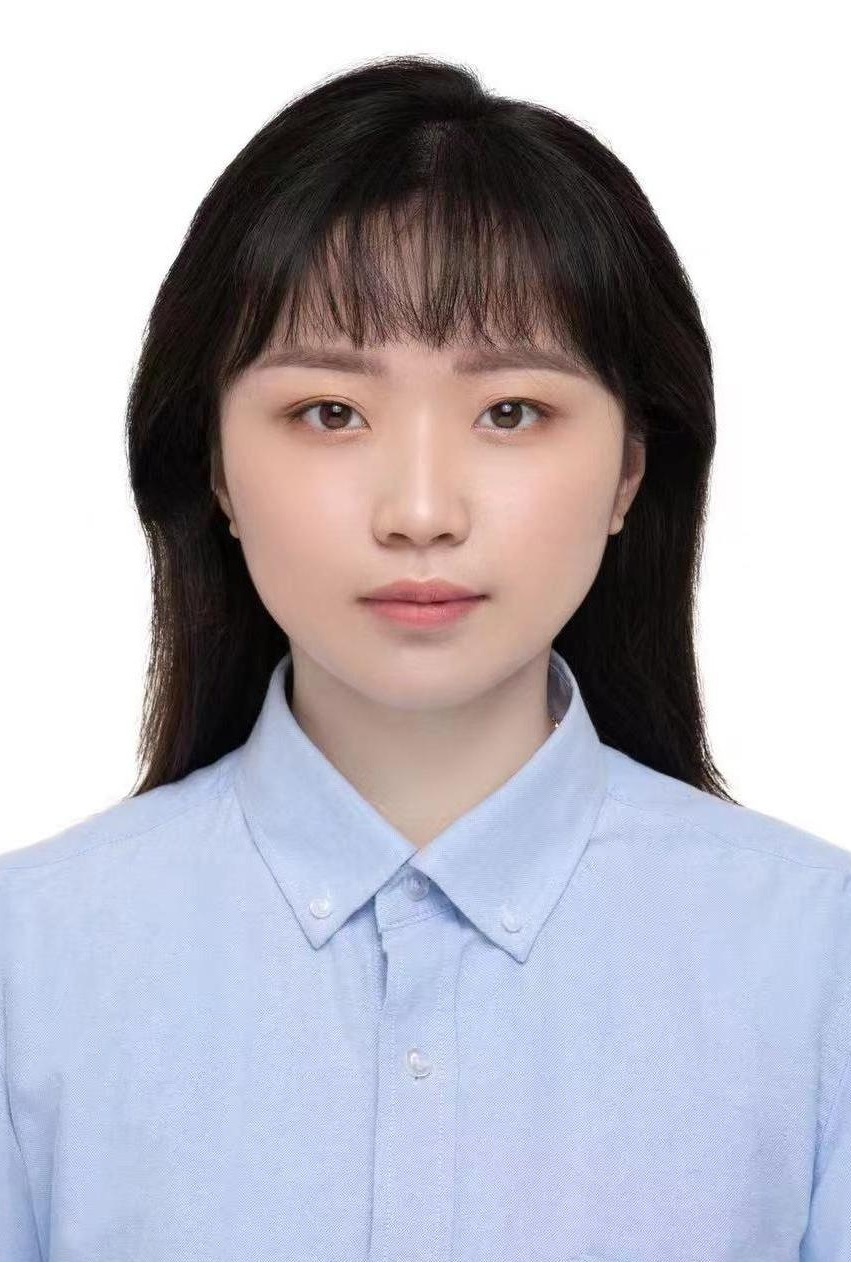}}]{Ailing Zhang} received the B.E. degree from the School of Compute Science and Engineering, Beihang University, in 2024. She is currently pursuing the M.S. degree in the School of Electronic and Computer Science, Peking University. Her research interests include visual editing, generation and understanding. 
\end{IEEEbiography}

\begin{IEEEbiography}[{\includegraphics[width=1in,height=1.25in,clip,keepaspectratio]{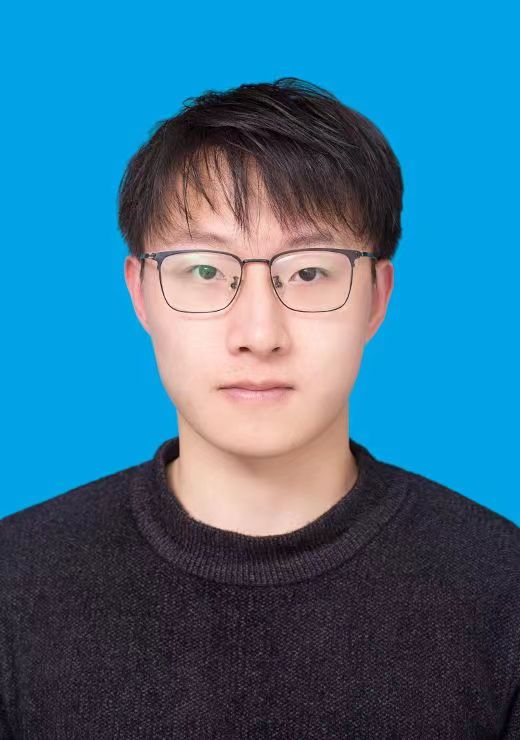}}]{Ruochong Zheng} received his Bachelor of Engineering degree in Software Engineering from Beijing Jiaotong University, Beijing, China, in 2024. He is currently a Master's candidate at the School of Information Engineering, Peking University. His research focuses on the intersection of computer vision and generative artificial intelligence, with in-depth exploration of cutting-edge topics such as 3D editing, protein structure generation, and video generation.
\end{IEEEbiography}

\begin{IEEEbiography}[{\includegraphics[width=1in,height=1.25in,clip,keepaspectratio]{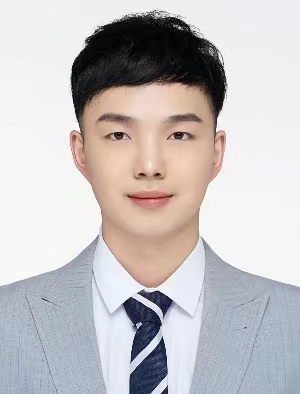}}]{Yufan Deng} received the B.E. degree from the School of Compute Science and Engineering, Shandong University, in 2024. He is currently pursuing the M.S. degree in the School of Electronic and Computer Science, Peking University. His research interests include visual editing, generation and understanding.
\end{IEEEbiography}

\begin{IEEEbiography}[{\includegraphics[width=1in,height=1.25in,clip,keepaspectratio]{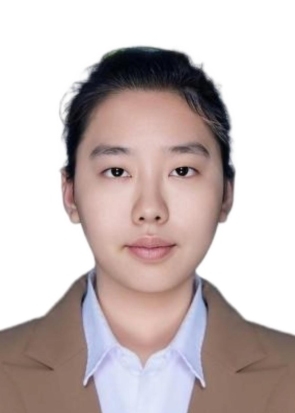}}]{Yuxin Qin } received the BSc degree in Economics and Finance from Tsinghua University, Beijing, China, in 2023. She is currently pursuing the MSc degree with the School of Information Engineering, Peking University Shenzhen Graduate School, Shenzhen, China. Her research interests include generative AI (AIGC), particularly in image and 3D generation. 
\end{IEEEbiography}

\begin{IEEEbiography}[{\includegraphics[width=1in,height=1.25in,clip,keepaspectratio]{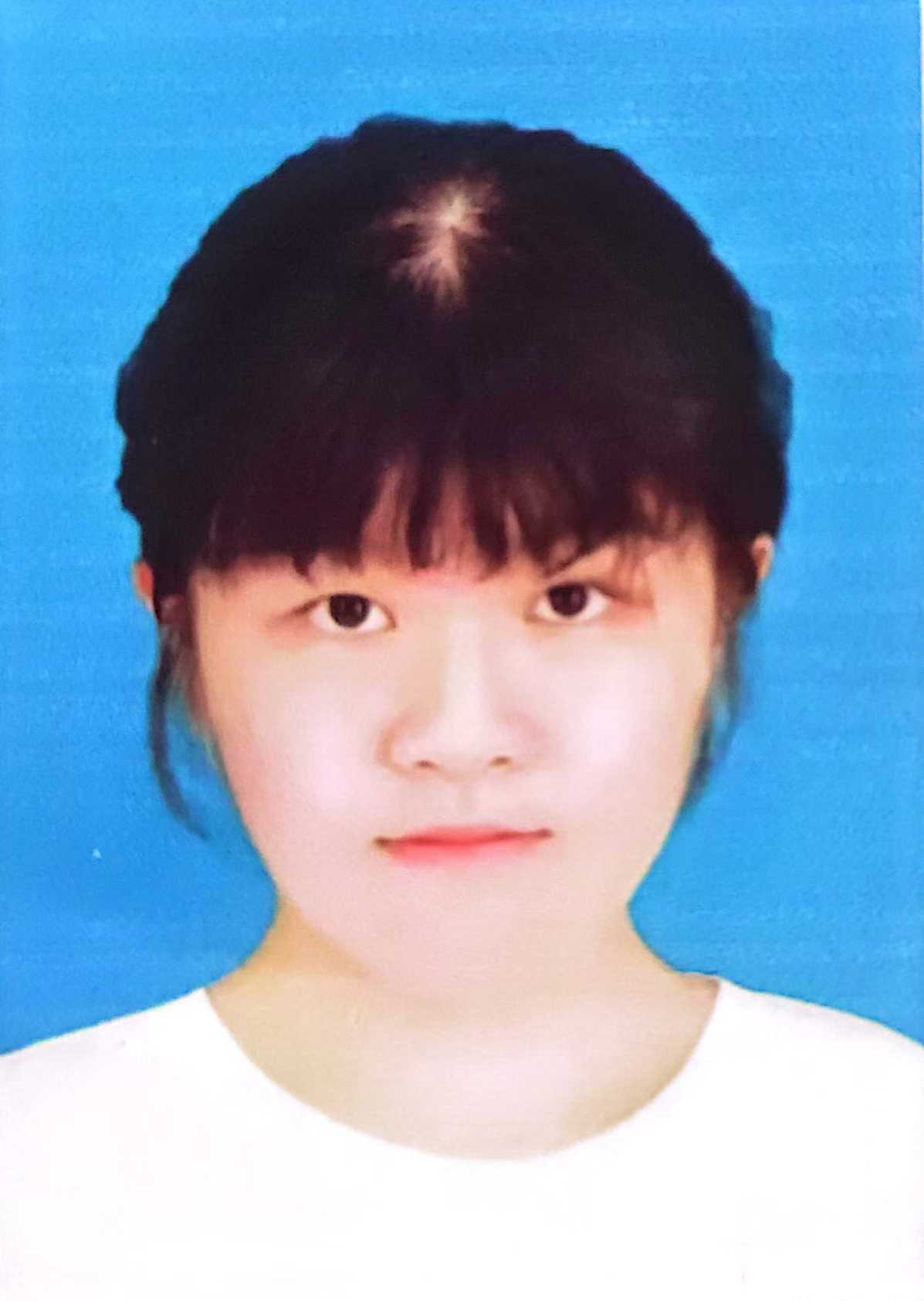}}]{Mulan Yang} received the Economics degree from Xi'anJiaotong University in 2025 and is curently a Master's candidate at Fudan University. Her completed coursework includes algebra, probability theory, Python data processing, stochastic processes, and data structures. Her research interests include  DPG-SMOEA (an algorithm combining diffusion model and genetic algorithm) and smart robo-advisory project.
\end{IEEEbiography}

\begin{IEEEbiography}[{\includegraphics[width=1in,height=1.25in,clip,keepaspectratio]{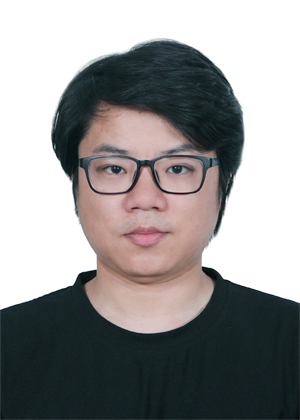}}]{Chang Liu}
received the B.S. degree from Jilin University, Changchun, Jilin, China, in 2012, and the Ph.D. degree from the University of Chinese Academy of Sciences, Beijing, China, in 2022.

He joined Tsinghua University, Beijing, in 2022, where he is currently a Research Assistant with
the Department of Automation, School of Information Science and Technology, Tsinghua University,
Beijing. He has published more than 50 papers in refereed conferences and journals. His research
interests include computer vision and machine learning.
\end{IEEEbiography}

\begin{IEEEbiography}[{\includegraphics[width=1in,height=1.25in,clip,keepaspectratio]{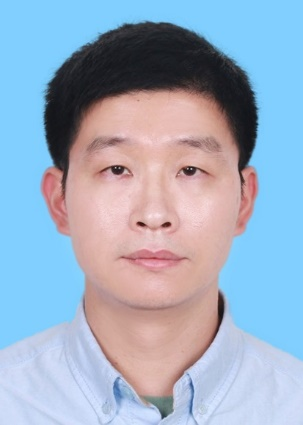}}]{Jie Chen} (Member, IEEE) received the M.Sc. and Ph.D. degrees from the Harbin Institute of Technology, China, in 2002 and 2007, respectively. He joined as the Faculty Member of the Shenzhen Graduate School, Peking University, in 2019. He is currently an Associate Professor with the School of Electronic and Computer Engineering, at Peking University. From 2007 to 2018, he worked as a Senior Researcher with the Center for Machine Vision and Signal Analysis, the University of Oulu, Finland. In 2012 and 2015, he visited the Computer Vision Laboratory, University of Maryland, and School of Electrical and Computer Engineering, Duke University, respectively. He was a Co-Chair of International Workshops at CVPR, ICCV, ECCV, ACCV, ACM MM and PRCV. He was a Guest Editor of special issues for IEEE TRANSACTIONS ON PATTERN ANALYSIS AND MACHINE INTELLIGENCE, IJCV, and Neurocomputing. He has been selected as a finalist for the ACM2022 Gordon Bell Special Prize. He has authored or coauthored more than 300 papers in top international journals and conferences. His research interests include computer vision, large language models, generative AI and its application for protein engineering. He is an Associate Editor of the Visual Computer. 
\end{IEEEbiography}


\newpage

\end{document}